\documentclass[11pt]{article}
\usepackage{float}
\usepackage{tikz}
\usetikzlibrary{arrows.meta,calc}
\usepackage[T1]{fontenc}
\usepackage[utf8]{inputenc}
\usepackage[margin=1in]{geometry}
\usepackage{lmodern}
\usepackage{microtype}
\usepackage{amsmath}
\usepackage{graphicx}
\usepackage{placeins}
\usepackage{booktabs}
\usepackage[numbers,sort&compress]{natbib}
\usepackage[hidelinks]{hyperref}
\newcommand{\arkbenchschoolmarks}{%
  \makebox[\textwidth][c]{\raisebox{-.5\height}{\includegraphics[width=.1815\textwidth]{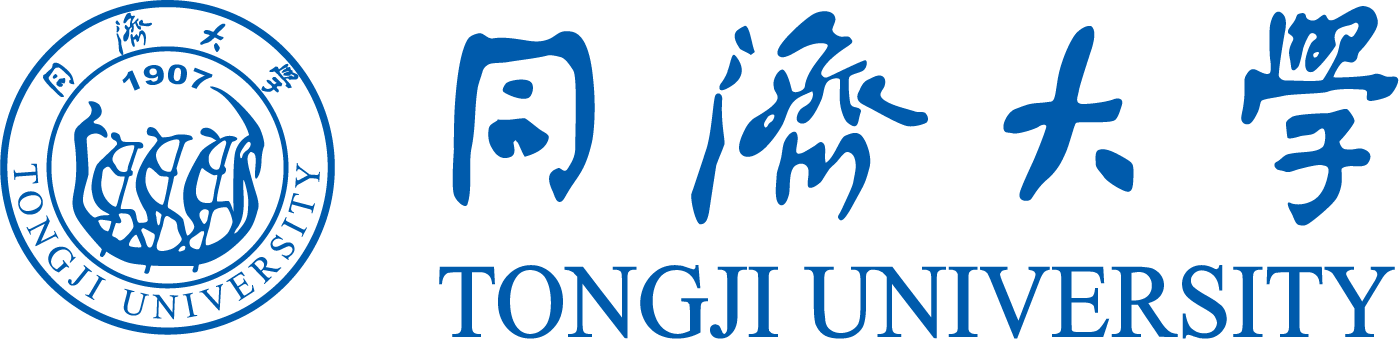}}\hspace{.015\textwidth}\raisebox{-.5\height}{\includegraphics[width=.1738\textwidth]{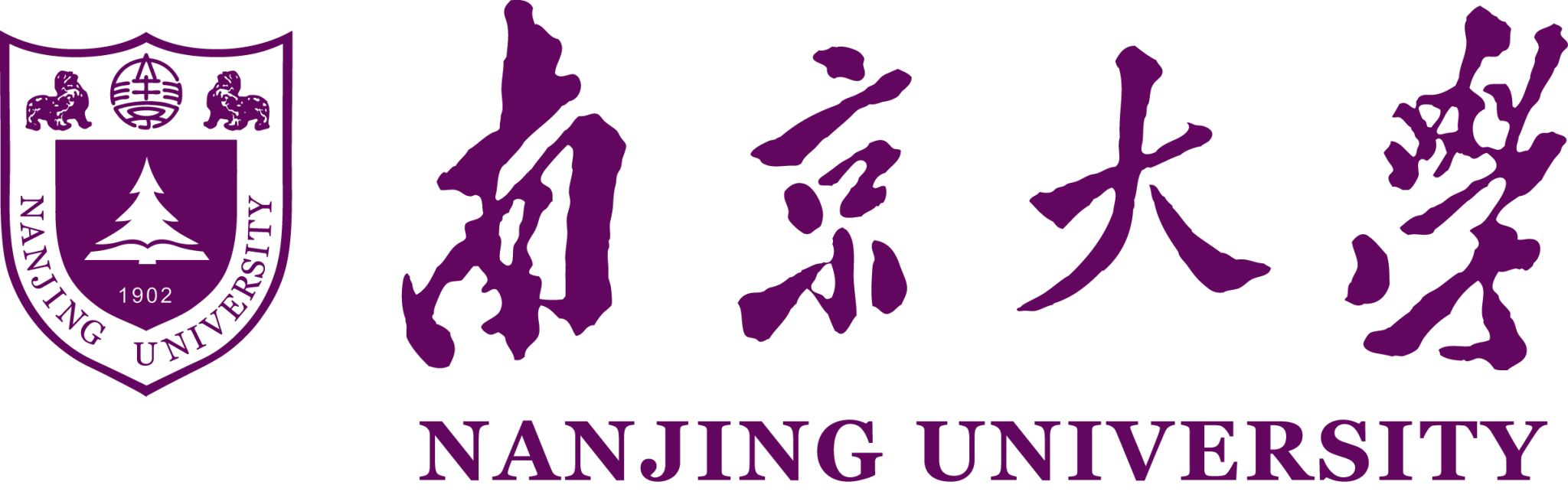}}\hspace{.015\textwidth}\raisebox{-.5\height}{\includegraphics[width=.2046\textwidth]{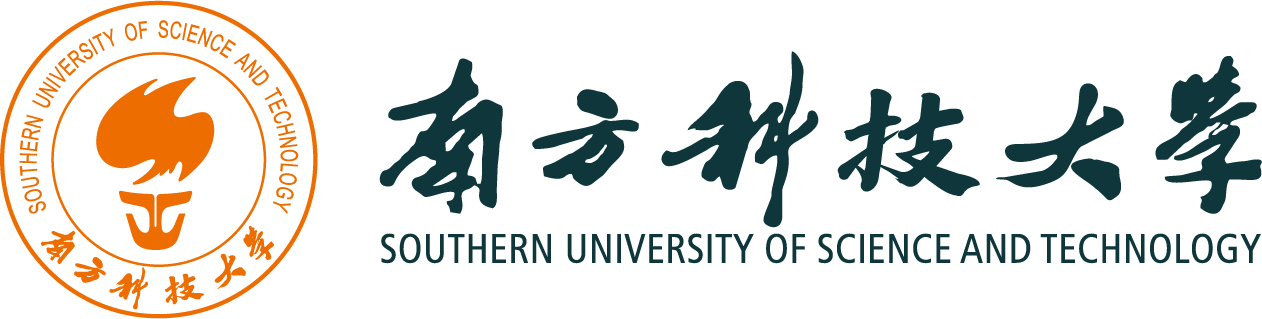}}\hspace{.015\textwidth}\raisebox{-.5\height}{\includegraphics[width=.1738\textwidth]{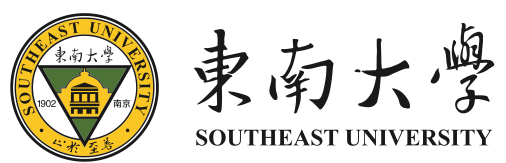}}\hspace{.015\textwidth}\raisebox{-.5\height}{\includegraphics[width=.2057\textwidth]{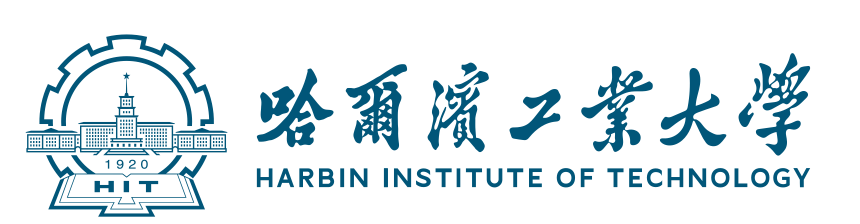}}}%
}
\AddToHookNext{shipout/foreground}{%
  \begin{tikzpicture}[remember picture,overlay]
    \node[inner sep=0pt,outer sep=0pt] at ([yshift=-65pt]current page.north)
      {\arkbenchschoolmarks};
  \end{tikzpicture}%
}
\title{\textbf{ArkBench: Can Agents Discover Synergy in Combinatorial Decision Spaces?}}
\author{\begin{tabular}{@{}c@{}}\begin{tabular}{@{}c@{\hspace{2.7em}}c@{}}\textbf{Tianai Sheng}\textsuperscript{1,*}&\textbf{Liangyu Li}\textsuperscript{1,*,\dag}\\[-1pt]\small\href{mailto:2551087@tongji.edu.cn}{2551087@tongji.edu.cn}&\small\href{mailto:lcc4321@tongji.edu.cn}{lcc4321@tongji.edu.cn}\end{tabular}\\[5pt]\normalsize Ruijia Feng\textsuperscript{2}\quad Peijia Hou\textsuperscript{3}\quad Yihua Lu\textsuperscript{4}\quad Haoxiang Xu\textsuperscript{5}\quad Zherui Zhao\textsuperscript{4}\\
  {\footnotesize \textsuperscript{1}\,Tongji University\quad \textsuperscript{2}\,Nanjing University\quad \textsuperscript{3}\,Southern University of Science and Technology}\\[1pt]
  {\footnotesize \textsuperscript{4}\,Southeast University\quad \textsuperscript{5}\,Harbin Institute of Technology (Weihai)}
\end{tabular}}
\date{November 2026}
\begin{document}
\maketitle
\begingroup
\renewcommand{\thefootnote}{}%
\footnotetext{\textsuperscript{*}\,Equal contribution.\quad \textsuperscript{\dag}\,Corresponding author.}%
\endgroup
\begin{abstract}
When LLM agents cooperate, they may overlook dependencies, make incompatible choices, or fail to maintain a shared plan. To better identify these problems and advance agent collaboration, we introduce ArkBench, which quantifies agents’ synergy awareness by evaluating whether they can leverage the gains that arise from combining cards. We build a parallelizable simulator based on Arknights with a visual decoupled agent interface and use it to evaluate eight models across 112 valid episodes at difficulty 12. ArkBench evaluates advantage and spatial composition, which capture agents' synergy awareness to select and position units. We compile 446 last-battle records representing 325 hours of expert gameplay. We use a fixed subset of 403 records to estimate alliance-pair weights for the advantage composition score. Our analysis identifies the observed failure mode.

\end{abstract}
\section{Introduction}\label{introduction}

\begin{figure*}[t]
  \centering
  \includegraphics[width=\textwidth]{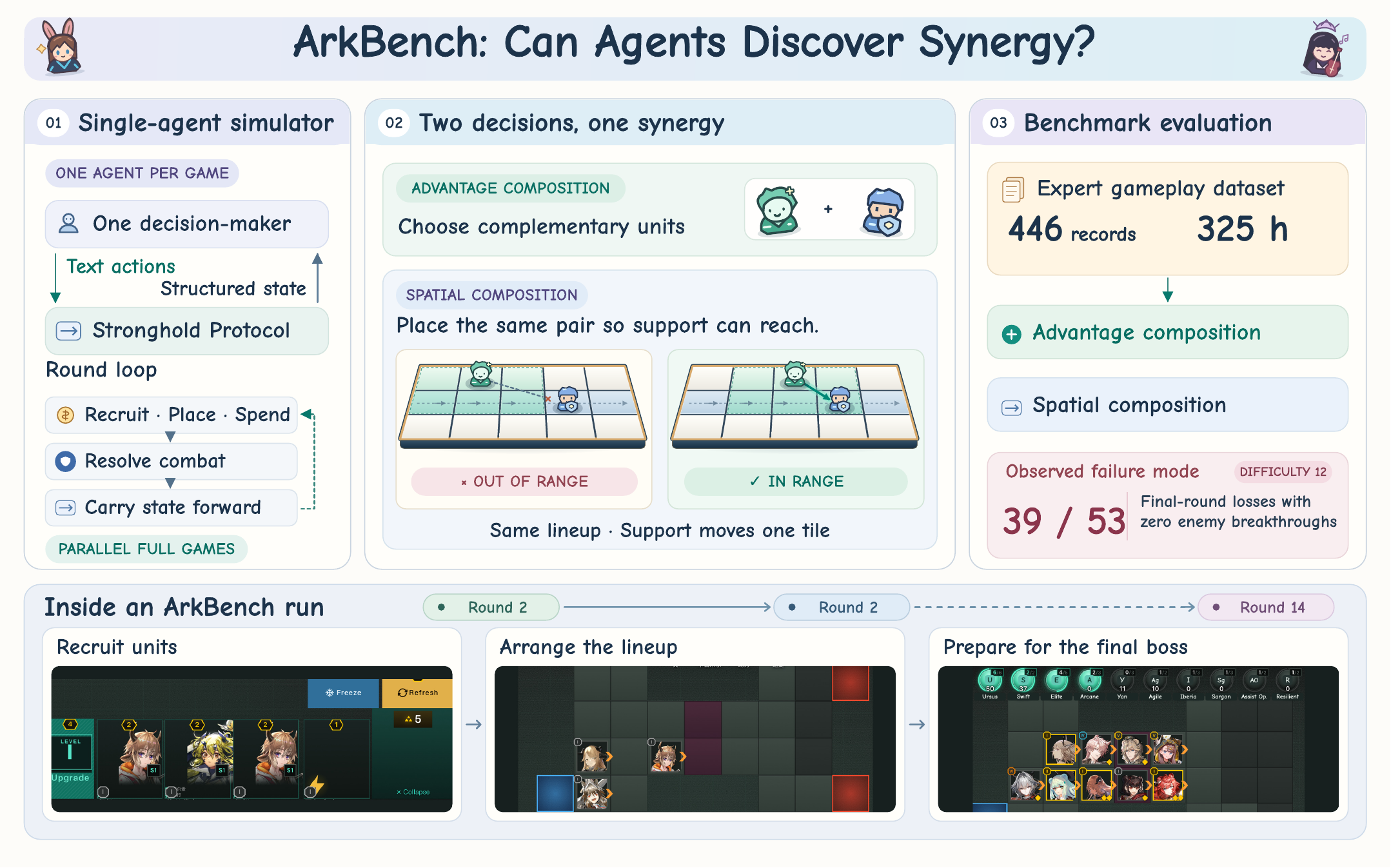}
  \caption{ArkBench evaluates how a single agent selects and positions complementary units.}
  \label{fig:arkbench-overview}
\end{figure*}

When multiple LLM agents work toward a shared goal, the quality of their individual actions does not guarantee the quality of their joint plan. Agents can overlook dependencies between actions~\citep{zhang2026asyncodebench,sun2025collabovercooked}, make incompatible choices~\citep{xia2026passesalone,hasan2026dpbench}, or lose track of what the team is trying to achieve~\citep{shu2026agentworld,khatua2026cooperbench}. Existing benchmarks evaluate team collaboration~\citep{sun2025collabovercooked} or strategic play over full episodes~\citep{lowe2026spirebench}, leaving open how to assess a single agent’s ability to coordinate interdependent decisions.

\vspace{\baselineskip}
This motivates a narrower question: Can an agent recognize when individual choices will reinforce or undermine one another? We refer to a single agent's actions on that understanding as \textbf{synergy awareness}. Evaluating synergy on a single agent decouples synergy awareness from the multi agent communicating harness, eliminating the impact on agents cooperation resulting from communication via the agents harness. 

\vspace{\baselineskip}
Based on this idea, we introduce ArkBench, a full-episode benchmark based on the Stronghold Protocol mode of Arknights. We build a parallelizable simulator, which decouples agent inputs from vision and enables agents to interact with the environment through text commands. Figure~\ref{fig:arkbench-overview} provides an overview of the benchmark. 

\vspace{\baselineskip}
ArkBench evaluates two forms of composition: advantage composition, selecting units with complementary abilities, and spatial composition, placing units so that those abilities can work together. We score advantage composition using recurring combinations in a fixed subset of the expert dataset, and assess spatial performance by counting enemy breakthroughs and measuring the fraction of initially deployed units knocked out.

\vspace{\baselineskip}
We find that agents with the same clear rate and mean rounds completed can differ in advantage composition, and that different agents lead in advantage composition and spatial performance.

\noindent\phantomsection\label{contributions}Our contributions are as follows:
\begin{itemize}
  \item \textbf{A parallelizable and visual decoupled simulator.} We adapt an existing simulator for the Stronghold Protocol mode of \textit{Arknights} to run full episodes in parallel and provide agents with structured observations and a text-based action interface.
  \item \textbf{An indicator of agents' ability to cooperate.} We introduce \textbf{synergy awareness} to evaluate a single agent's ability to cooperate, eliminating the impact on agents cooperation resulting from communication via the agents harness. 
  \item \textbf{A benchmark for strategic coordination.} We introduce a two-dimensional evaluation framework that features \textbf{advantage composition} and \textbf{spatial composition}. Under which we can evaluate an agent's synergy awareness.
  \item   \textbf{A high-quality dataset from human experts.} We compile 446 last-battle records representing 325 hours of gameplay from players in the top 10\% by playtime in \textit{Arknights}' official Stronghold Protocol mode. The records document active alliances, visible stack counts, and last-battle rounds, providing a human reference for advantage composition.
  \end{itemize}
\section{Related Work}\label{related-work}

\textbf{Arknights.} In \emph{Arknights}, the effect of a deployed unit depends on its position, direction and synergy with other units. \citet{xu2021towerdefense} drew on Arknights for level generation because its role-playing mechanics make difficulty harder to balance. \citet{nomura2024arknights} used its diverse roster and unit-specific skills to test whether agents could adapt to randomly assigned teams.  Separately, \citet{safira2026arknights} chose Integrated Strategies for graph analysis because it has branching routes between encounters and distinct enemy paths within battles. 

ArkBench uses Stronghold Protocol in Arknights because alliance bonuses reward complementary unit choices, while attack and support ranges make their effectiveness depend on placement. What's more, we can easily acquire large quantities of high quality data through game communities due to the game's high visibility.

\vspace{\baselineskip}
\textbf{Game benchmarks for LLMs.} 
BALROG~\citep{paglieri2025balrog} evaluates language and vision-language agents across existing game environments. TowerMind~\citep{wang2026towermind} focuses on tower defense, studying planning and tactical adaptation with pixel, text, and structured observations. AdvGameBench~\citep{yuan2025tracing} uses separate tower-defense, auto-battler, and turn-based combat environments to measure planning, strategy revision, and decisions under resource constraints. SpireBench~\citep{lowe2026spirebench} compares risk-taking across full runs of \emph{Slay the Spire} using agent trajectories and human gameplay records. 

Compared with static text benchmarks, game benchmarks expose agents to environment dynamics: the game state evolves in response to both the agent's actions and events in the game. As the state changes, so do the available choices and the value of combining them, allowing us to test whether agents can exploit synergy as conditions change. ArkBench likewise evaluates complete episodes, with a focus on how team composition, spatial placement, and resource allocation affect one another within a single agent's strategy.

\vspace{\baselineskip}
\textbf{Game simulators and harnesses for agents.} \citet{zhang2025harness} separate perception, memory, and reasoning to study their effects across games. AgenticSTS~\citep{cheng2026agenticsts} uses bounded retrieval to isolate memory components in \emph{Slay the Spire 2}, while AutoHarness~\citep{lou2026autoharness} synthesizes code to prevent illegal actions. Outside games, Harness-Bench~\citep{yao2026harnessbench} measures how model and harness configurations affect task completion, efficiency, and failures in realistic workflows. \citep{arknights2026alliance,strongholdprotocol} builds a simulator based on Arknights.

We rebuild a parallelizable simulator based on \citep{arknights2026alliance,strongholdprotocol}, which decouples agent inputs from vision and enables agents to interact with the environment through text commands. 

\vspace{\baselineskip}
\textbf{Synergy and coordination.} Collab-Overcooked~\citep{sun2025collabovercooked} and CooperBench~\citep{khatua2026cooperbench} study how separate agents coordinate their actions in cooperative games and coding tasks, respectively. \citet{riedl2026emergent} uses information decomposition to distinguish cross-agent complementarity from dependencies that arise over time without coordinated behavior. ArkBench studies synergy from the perspective of a single agent, which decouples synergy awareness from the multi agent communicating harness, eliminating the impact on agents cooperation resulting from communication via the agents harness.

\section{ArkBench}\label{what-strategic-coordination-means}

\subsection{Game Environment: Stronghold Protocol}\label{sec:game-environment}

\emph{Stronghold Protocol} is a mode in \emph{Arknights} that combines team building with tower defense~\citep{arknights2026alliance,strongholdprotocol}. Each round begins with preparation: the player spends limited funds to recruit units from a refreshable shop or invest in upgrades, then places units on a grid and chooses which direction they face. Once preparation ends, combat resolves automatically. Enemies advance along designated routes, and breakthroughs can cost life points. The player adapts the lineup across rounds to survive and defeat the final boss.

Units with shared affiliations or traits can activate bonuses called \emph{alliances}. A lineup can activate several alliances at once, and their effects can interact. Placement matters because a unit's position and facing determine which routes it covers and which allies it can support. Appendix~\ref{app:alliance-mechanics} lists the activation conditions and effects of each alliance.

\begin{figure}[!htbp]
  \centering
    \includegraphics[width=\linewidth]{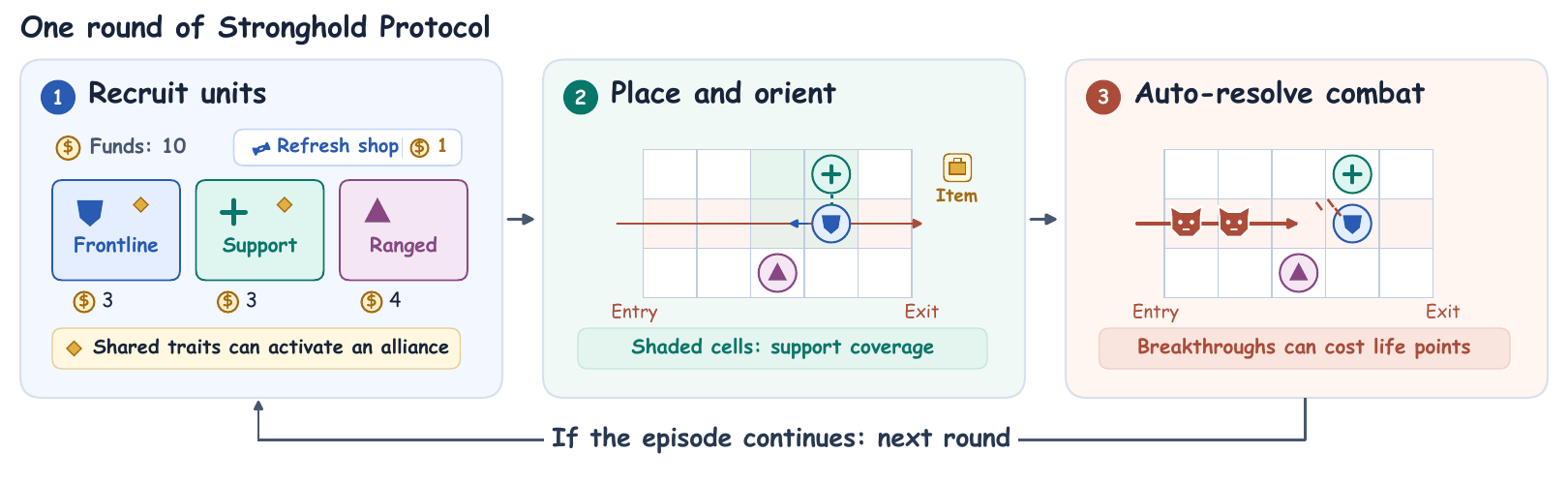}
  \caption{A round of Stronghold Protocol.}
  \label{fig:stronghold-round}
\end{figure}

Figure~\ref{fig:stronghold-round} illustrates one round of play. A round consists of recruitment, deployment, and an automatically resolved battle. We use \textit{battle} to refer specifically to the combat stage, not the entire round. Each round has three stages. In Stage 1, the player spends funds at the shop to recruit units. In Stage 2, the player places units on the grid, chooses their facing, and equips items. In Stage 3, the simulator resolves combat automatically.

\FloatBarrier

\subsection{Agent Interface}\label{agent-interface}

We build a simulator called ArkSim based on an existing simulator of \emph{Arknights: Stronghold Protocol} to expose a structured, non-visual interface. At each decision point, the agent receives the current state, including the board, available units, resources, active bonuses, and upcoming enemies. It can submit a single action or, during preparation, an ordered plan. The harness executes actions in order and returns execution feedback and updated state at the next decision point. In each episode, the harness records observations, actions, and battle outcomes for analysis and replay. ArkSim can run in parallel and decouples agent inputs from vision and enables agents to interact with the environment through text commands. 

\begin{figure}[!htbp]
  \centering
  \includegraphics[width=0.94\linewidth]{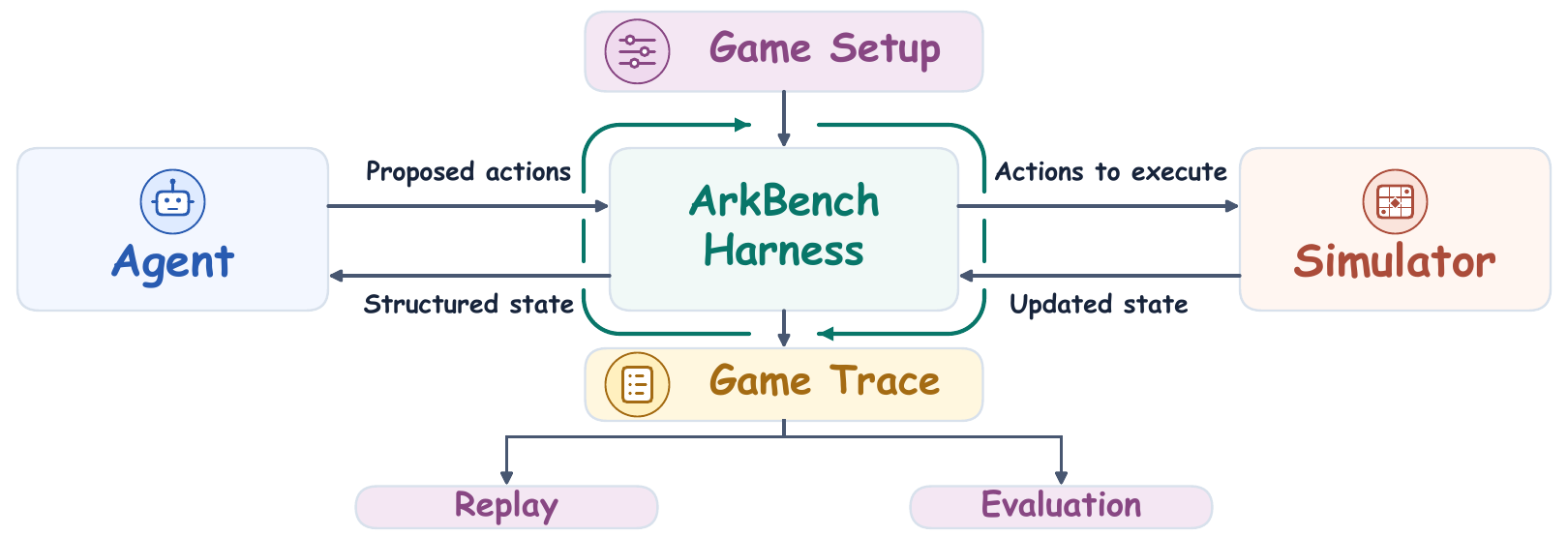}
  \caption{Agent interaction and evaluation workflow. }
  \label{fig:workflow}
\end{figure}

Figure~\ref{fig:workflow} summarizes the interaction loop.

\subsection{Evaluation Objective}\label{evaluation-objective}

\begin{figure}[!htb]
  \centering
  \includegraphics[width=0.76285\linewidth]{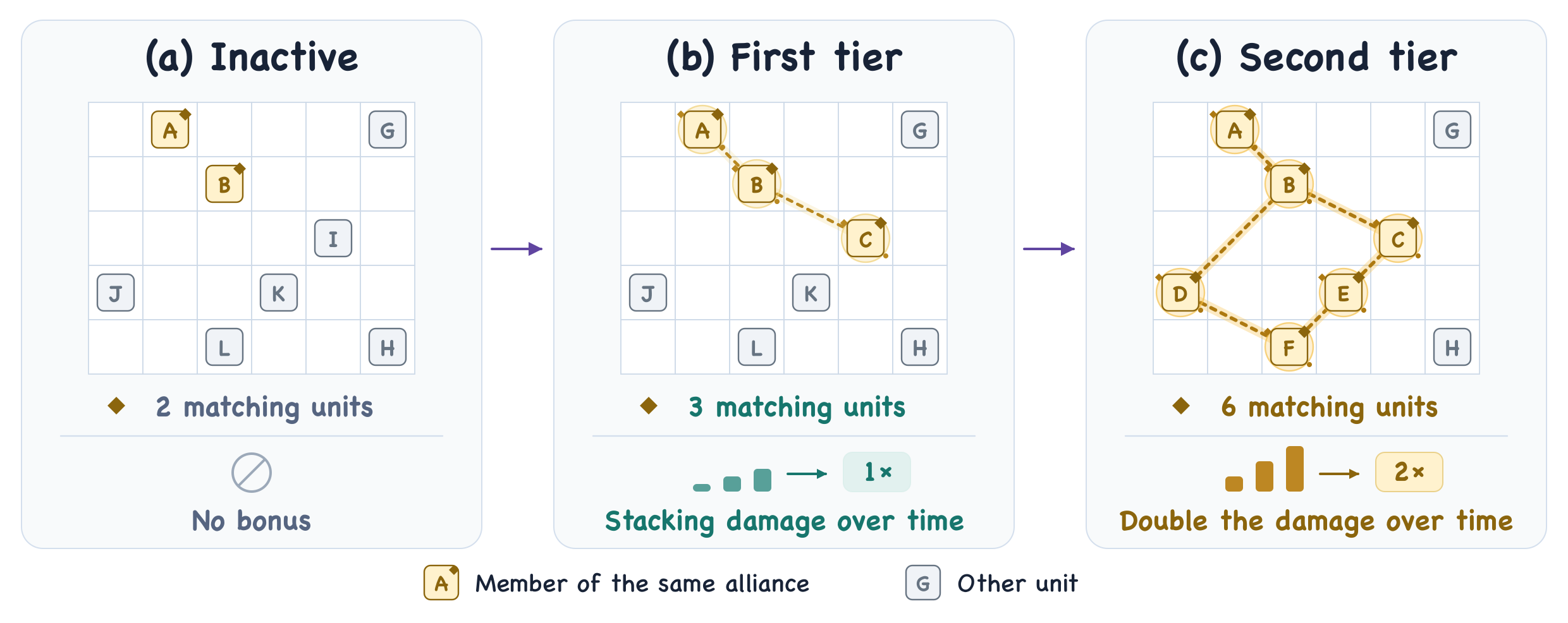}\par\smallskip
  \includegraphics[width=0.63\linewidth]{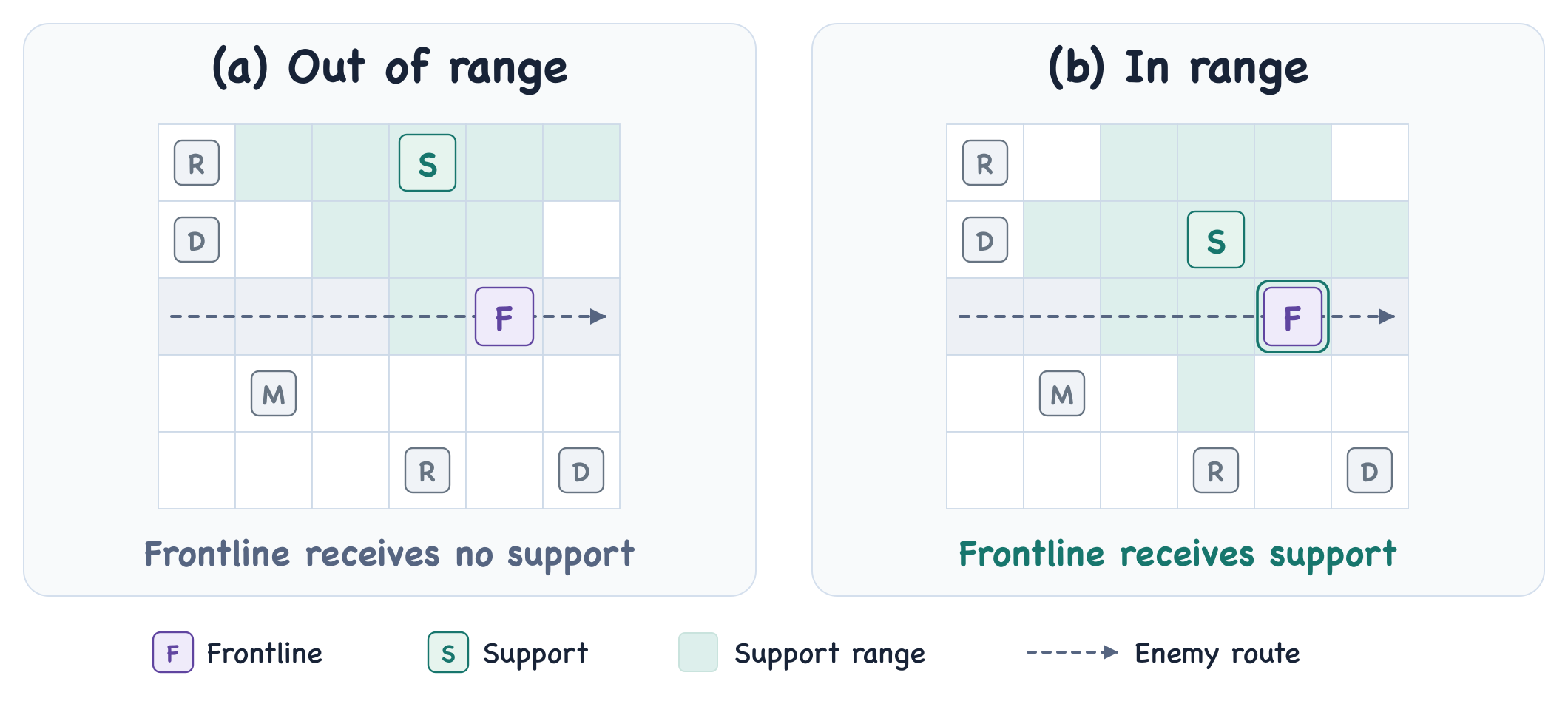}
  \caption{Two dimensions of synergy awareness. Top: changing the lineup unlocks stronger alliance effects. Bottom: moving the support unit brings the frontline unit into range.}
  \label{fig:coordination-layers}
\end{figure}

ArkBench evaluates \textbf{synergy awareness}: a single agent's ability to recognize and exploit interactions among its choices. Our simulator decouples the agent’s inputs from visual observations and allows it to interact with the environment through text commands. We evaluate synergy awareness through two dimensions: \textbf{Advantage composition} concerns which units to select so that their abilities and bonuses complement each other. \textbf{Spatial composition} concerns where to place and orient those units so that their abilities can work together. The agent makes both decisions throughout a game, adapting its lineup to changing resources and enemy waves. For example, a support unit and a frontline unit may complement each other, but that benefit depends on whether the frontline unit is within support range. Figure~\ref{fig:coordination-layers} illustrates both dimensions. Unit abilities guide placement, while gaps in coverage guide unit selection.

\section{Experiments}\label{benchmark-protocol-and-metrics}

We use full episodes to compare how far agents progress, which alliances they combine, and how their lineups perform in combat. We report advantage and spatial composition separately so that differences in strategy remain visible even when agents achieve similar episode outcomes.

\subsection{Experimental Setup}\label{sec:experiments-setup}

The environment offers 20 difficulty levels. In the pilot (Table~\ref{tab:pilot-difficulty}), five of the six GPT configurations averaged within one round of the 14-round ceiling at difficulties 5 and 10. At difficulty 15, five configurations recorded no clears. We selected difficulty 12 because 26 of 30 games reached the final round, while model-level clear counts ranged from zero to five.

\begin{table}[!htbp]
  \centering
  \caption{Pilot results by model and difficulty. Each cell shows mean rounds cleared and games cleared (out of five), respectively. All runs use medium reasoning.}
  \label{tab:pilot-difficulty}
  \begin{tabular}{lcccc}
    \hline
    Model & Difficulty 5 & Difficulty 10 & \textbf{Difficulty 12} & Difficulty 15 \\
    \hline
    GPT-6.2 Astra & 14.0 / 5 & 13.8 / 4 & \textbf{14.0 / 5} & 12.6 / 0 \\
    GPT-6.2 Sol   & 13.8 / 4 & 13.8 / 4 & \textbf{13.8 / 4} & 12.6 / 0 \\
    GPT-6 Astra   & 13.6 / 3 & 13.8 / 4 & \textbf{13.2 / 1} & 13.6 / 3 \\
    GPT-6 Sol     & 13.6 / 3 & 13.2 / 2 & \textbf{13.0 / 1} & 11.6 / 0 \\
    GPT-5.6 Sol   & 13.4 / 2 & 13.2 / 1 & \textbf{13.0 / 0} & 12.0 / 0 \\
    GPT-5.6 Luna  & 11.4 / 0 &  9.0 / 0 & \textbf{10.6 / 0} &  7.4 / 0 \\
    \hline
  \end{tabular}
\end{table}

The main difficulty-12 evaluation includes 112 valid episodes: 17 for each of the six GPT configurations, five for DeepSeek Flash, and five for GLM-5.3 Flash.

\begin{figure}[!htbp]
  \centering
  \includegraphics[width=0.98\linewidth]{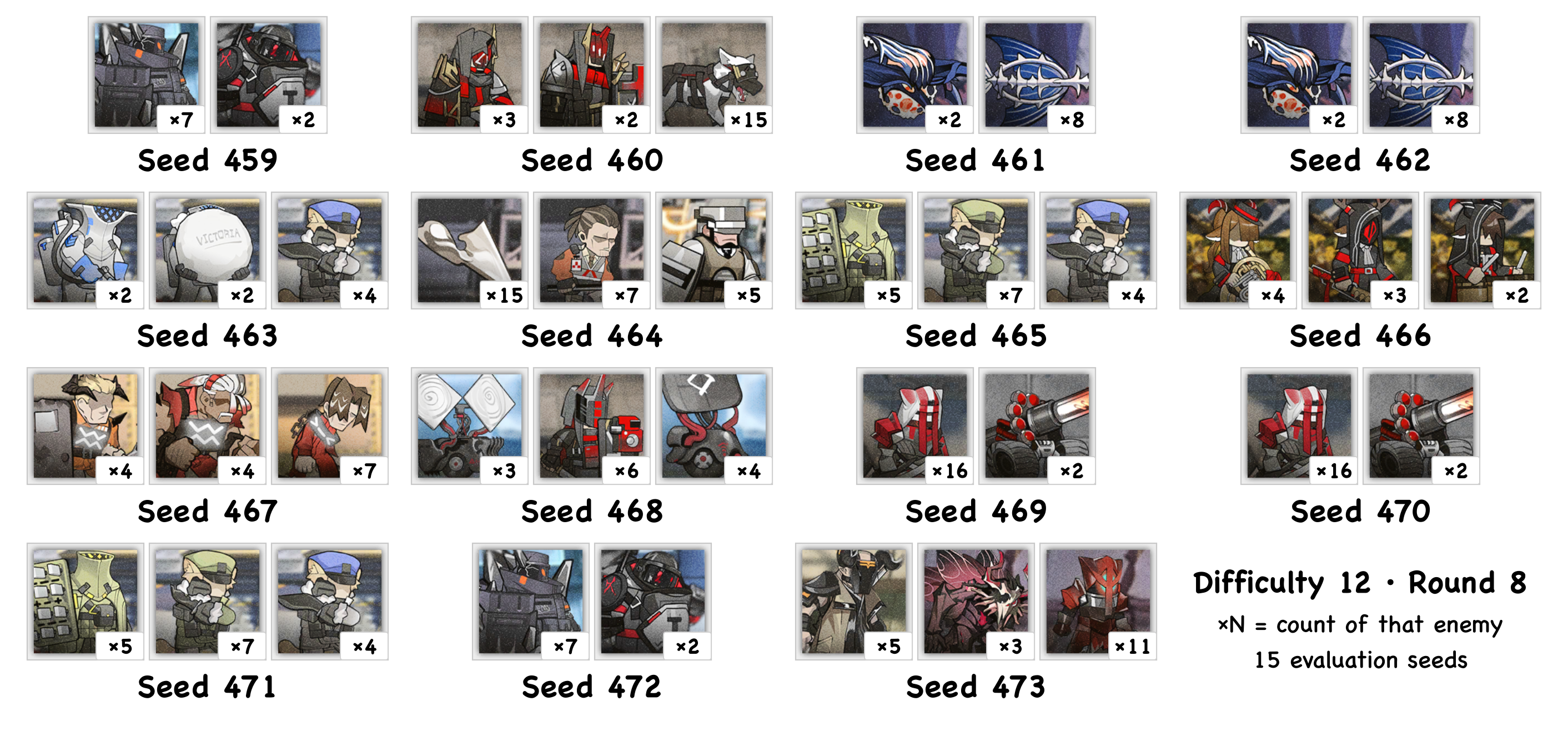}
  \caption{Enemy previews at difficulty 12, round 8. The simulator shows 11 distinct rosters across the 15 evaluation seeds. Enemy portraits are from \emph{Arknights}.}
  \label{fig:seed-enemy-previews}
\end{figure}

Figure~\ref{fig:seed-enemy-previews} illustrates how enemy rosters vary across evaluation seeds at a fixed difficulty and round.

\subsection{Scoring}\label{arkbench-scoring}

\textbf{Advantage composition.}
In Stronghold Protocol, placing units with shared affiliations or traits can activate alliance bonuses. An alliance bonus grants additional combat effects when activated. Depending on the alliance, these effects can increase attack power or attack speed, or improve survivability by restoring health or reducing damage taken. What's more, alliance bonuses can interact with one another. See Appendix~\ref{app:alliance-mechanics} for details. Our score uses recurring alliance pairs from human experts as a reference for the combinations agents select.

\begin{figure}[!t]
  \centering
  \includegraphics[width=0.96\linewidth]{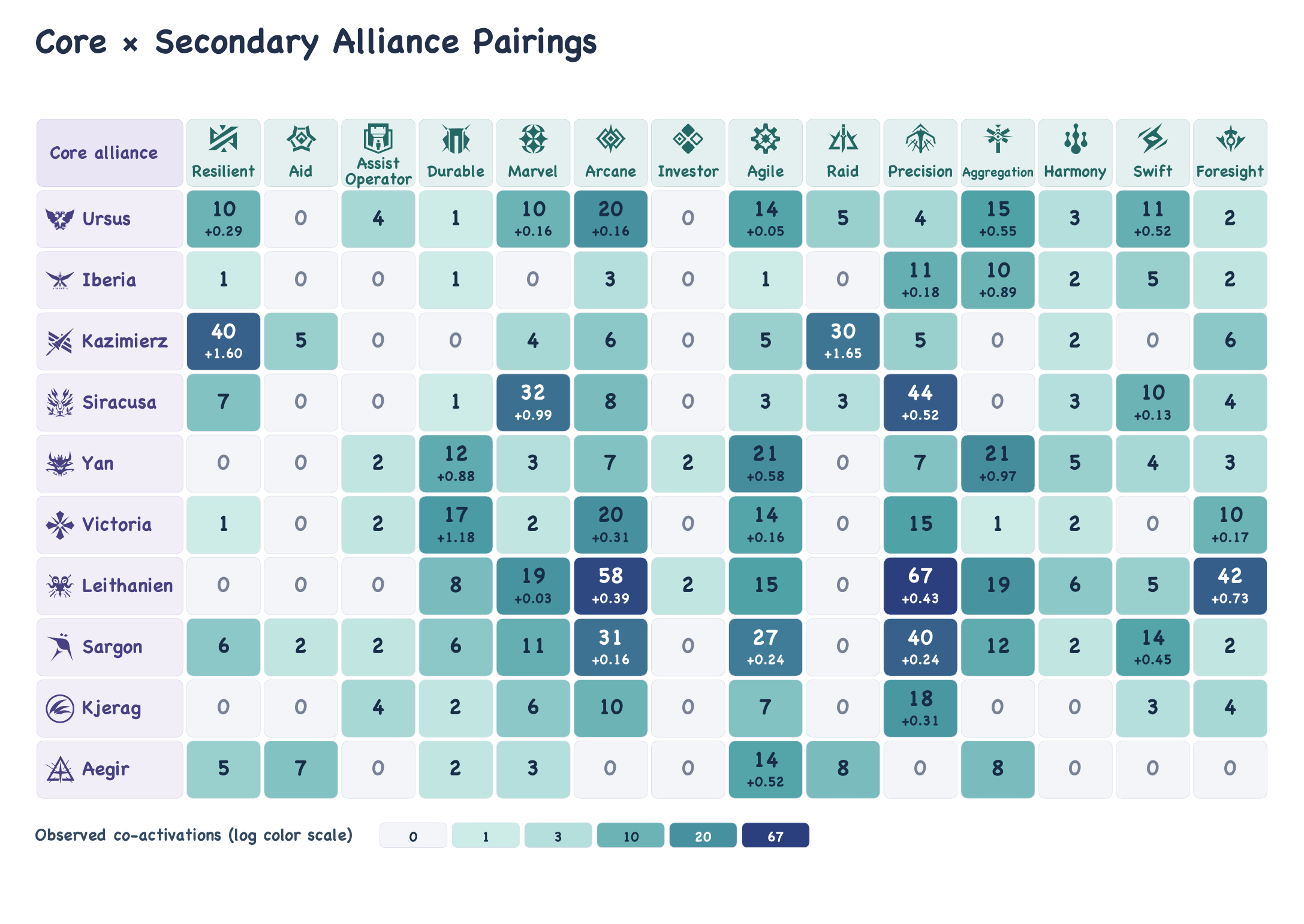}
  \caption{Alliance pairings across 446 expert last-battle records.}
  \label{fig:alliance-pairings}
\end{figure}

\emph{Learning pair weights.}
We estimate alliance-pair weights from 403 end states from human expert (Appendix~\ref{app:human-reference}). For two distinct alliances $i$ and $j$, let $O_{ij}$ be the number of records in which both are active. We compute two expected co-activation counts: for $E_{ij}$, we group records by their last-battle round; for $E^*_{ij}$, we further split each round group into bins by the number of eligible active alliances. In each group $g$ of $n_g$ records, let $n_{ig}$ and $n_{jg}$ be the numbers in which $i$ and $j$ are active, respectively. Under independence, the expected count in that group is $n_{ig}n_{jg}/n_g$. We sum these counts across groups for each baseline. For pairs observed together in at least 10 records spanning at least three source groups, we assign a weight using the smaller of the two smoothed observed-to-expected ratios:
\begin{equation}
  w_{ij}=\max\left(0,\log_2\min\left\{
    \frac{O_{ij}+5}{E_{ij}+5},
    \frac{O_{ij}+5}{E^*_{ij}+5}
  \right\}\right).
  \label{eq:alliance-weight}
\end{equation}
All other pairs receive zero weight. By taking the smaller ratio, we assign high weights only to alliance pairs that co-occur substantially more often than expected under both baselines. Figure~\ref{fig:alliance-pairings} visualizes the observed co-occurrences and positive pair weights for core--secondary alliance pairs in whole dataset.

\emph{Scoring an episode.}
Let $A_e$ be the set of eligible alliances active in episode $e$ at the start of its last battle. Let $P_e$ denote the number of unordered pairs in $A_e$. If $P_e>0$, the advantage composition score is the average pair weight:
\begin{equation}
  S_e=\frac{1}{P_e}\sum_{\{i,j\}\subseteq A_e}w_{ij}.
  \label{eq:composition-score}
\end{equation}
The mean includes all unordered pairs, including pairs within the same alliance category and pairs with zero weight. For example, three eligible alliances whose pair weights are $0$, $0$, and $0.423$ yield $S_e=0.141$. Episodes with fewer than two eligible alliances are unscorable. For each model and difficulty, we report the mean over scorable episodes and their fraction among valid episodes.

We report stack depth separately. The stack count determines how strong an alliance is. For example, an alliance may grant an attack bonus once activated, and additional stacks can increase that bonus. 

\textbf{Spatial composition.}
For battle $b$, let $N_b$ be the number of units deployed at its start, $D_b$ the number of those units knocked out at least once, and $L_b$ the number of enemy breakthroughs. A unit contributes at most once to $D_b$, even if it returns to combat. We report the knockout fraction $D_b/N_b$ alongside $L_b$; the fraction is undefined for $N_b=0$. Across battles, we pool the knockout fraction as $\sum_b D_b/\sum_b N_b$ and sum breakthroughs separately. The bottom panel of Figure~\ref{fig:coordination-layers} illustrates how changing a placement affects support coverage.

The pooled knockout rate measures how widely knockouts affect the starting lineup. We also report the mean knockout events per battle, $\sum_b K_b/B$, where $B$ is the number of battles and $K_b$ counts every knockout of an initially deployed unit in battle $b$. This measures how often units are knocked out, including after returning to combat. For example, if one of six starting units is knocked out twice and the others stay up, the knockout rate is $1/6$ and the event count is two.

The two knockout metrics capture different aspects of lineup survival. The knockout rate indicates how widely losses spread across the starting lineup, while knockout events per battle show how often units are taken out of action, including after they return to combat. Read alongside enemy breakthroughs, these metrics distinguish lineups that hold their lanes while keeping most units in play from those that achieve similar coverage despite repeated knockouts.

\subsection{Overall Performance}\label{sec:experiments-overall}

We use mean rounds completed as the primary measure of progress and report full completion. The eight models cleared 34 of 112 episodes at difficulty 12. GPT-6.2 Astra and GPT-6.2 Sol each averaged 13.65 completed rounds and achieved 64.7\% full completion. DeepSeek Flash and GLM-5.3 Flash averaged 12.80 and 10.80 completed rounds, respectively; neither cleared an episode.

\begin{figure}[!htbp]
  \centering
  \includegraphics[width=\linewidth]{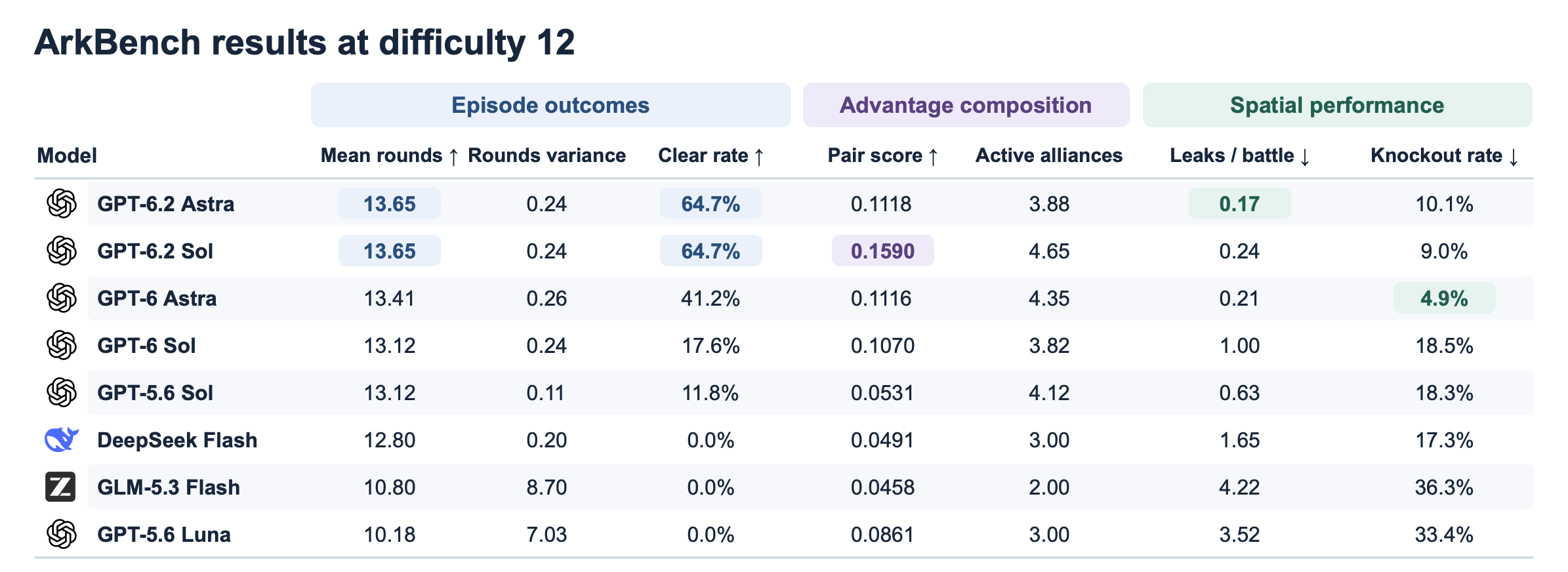}
  \caption{Model performance at difficulty 12. Spatial metrics use all 1,507 battles from 112 valid episodes, including final battles.}
  \label{fig:results-d12}
\end{figure}

Figure~\ref{fig:results-d12} shows that models lead on different dimensions. GPT-6.2 Astra and Sol tie for the highest mean rounds completed (13.65) and clear rate (64.7\%), while Sol achieves a higher advantage composition score (0.1590 vs. 0.1118). Across all played battles, GPT-6.2 Astra records the fewest enemy breakthroughs per battle (0.17), while GPT-6 Astra records the lowest knockout rate (4.9\%). These results distinguish the alliances models combine and how their lineups defend from whether they complete the game.

At difficulty 12, GPT-6.2 Sol led in alliance composition, GPT-6 Astra had the lowest knockout rate, and GLM-5.3 Flash showed the most variable round progression.

\subsection{Advantage Composition}\label{sec:experiments-functional}

For each episode, we score the alliances active at the start of its last round using the fixed pair weights estimated from our dataset. We report the number of active alliances and their stack depth. The advantage score captures which alliances are active together; stack depth describes how far their bonuses have been developed. Episodes with fewer than two eligible alliances are unscorable rather than assigned a zero.

GPT-6 Sol and GPT-5.6 Sol each completed 13.12 rounds on average at difficulty 12 and activated a similar number of alliances (3.82 and 4.12, respectively). Their mean advantage scores, however, were 0.1070 and 0.0531. The reference therefore distinguishes the combinations the models assembled even when progress and activation counts are similar.

\subsection{Spatial Composition}\label{sec:experiments-spatial}

We compute enemy breakthroughs per battle, the pooled knockout rate, and mean knockout events per battle over all 1,507 battles played in the 112 valid difficulty-12 episodes, including final battles. GPT-6.2 Astra recorded the fewest breakthroughs per battle (0.17), and GPT-6 Astra recorded the lowest knockout rate (4.9\%) and the fewest knockout events per battle (0.45). Across models, 264 knockout events occurred after a starting unit had already been knocked out in the same battle. These metrics summarize the performance of each model's deployed lineups across the battles it played, including both unit selection and placement.

We analyze the final objective separately. Of the 112 valid difficulty-12 episodes, 59 reached the final battle but failed to complete the objective. Of those 59, 43 recorded no enemy breakthroughs in that battle. Reporting final-objective completion separately captures failures that breakthrough counts miss.

\begin{figure}[H]
  \centering
  \includegraphics[width=0.84\linewidth]{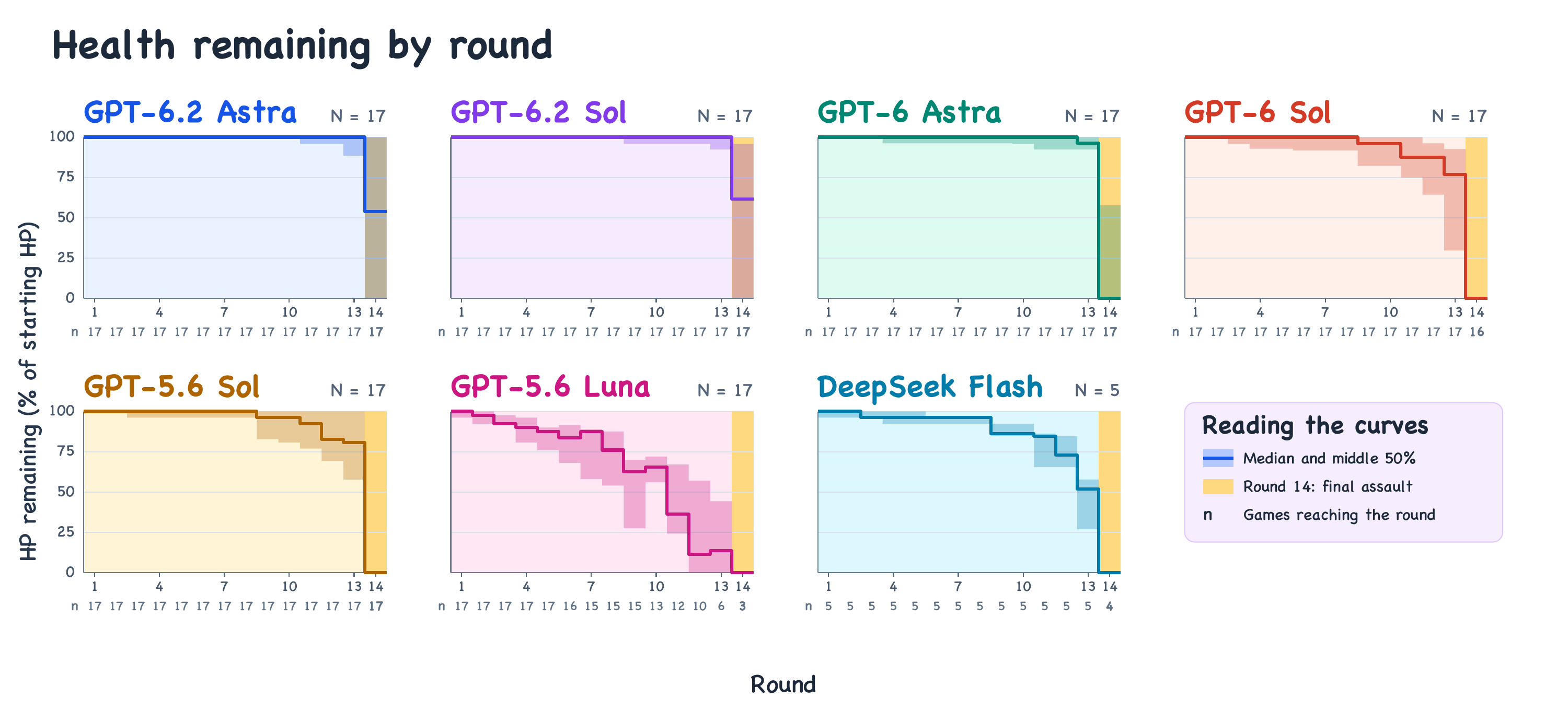}
  \caption{Life points by round for GPT and DeepSeek Flash at difficulty 12 (\% of starting LP).}
  \label{fig:hp-d12}
\end{figure}

Figure~\ref{fig:hp-d12} shows when the models lose life points, with the final battle highlighted. The sharp drop in round 14 includes episodes that did not complete the final objective, even when no enemies broke through.

\FloatBarrier

\section{Discussion}\label{sec:discussion}

ArkBench studies synergy awareness within a single decision-maker. Giving one agent control over recruitment and placement removes the need for agents to exchange information or agree on a plan, but preserves the dependencies that make coordination necessary. A support unit may complement the lineup and still contribute little if its range misses the units it is meant to support. The evaluation therefore asks whether an agent can make choices that work together in a changing environment, without attributing its performance to inter-agent communication.

The two composition metrics reveal differences that episode outcomes alone do not show. GPT-6.2 Astra and Sol have the same mean progress and clear rate, but Sol's alliance pairings score higher against the human reference. That score describes the combinations the agent selects. The spatial metrics complement it by showing how each model’s lineups performed in battle and summarize how each model's lineups performed across the battles it played. GPT-6.2 Astra had the fewest enemy breakthroughs per battle, while GPT-6 Astra had the lowest knockout rate. These comparisons reflect both lineup choices and the battles each model reached. 

Agents often progressed through the ordinary rounds but struggled to defeat the final boss. The zero-breakthrough losses in Section~\ref{sec:experiments-spatial} are consistent with a conservative approach: a lineup can reliably hold enemy routes without dealing enough damage to defeat the boss.

\section{Conclusion}\label{sec:conclusion}

We introduce ArkBench to evaluate synergy awareness in a single agent. By giving one agent control over an entire lineup, ArkBench preserves dependencies among decisions without requiring communication between agents. We measure two dimensions: advantage composition, which captures the alliance combinations an agent assembles, and spatial composition, which captures how its deployed lineup performs in battle. We compile 446 final-battle records from 325 hours of expert gameplay and use a subset to establish a reference for alliance combinations. Evaluations of seven models at difficulty 12 show that models with the same clear rate and mean rounds completed can differ in advantage composition, and that different models lead in advantage composition and spatial performance. We also find that some lineups prevent every enemy breakthrough in the final battle yet fail to defeat the boss, separating the ability to hold a position from the ability to complete the objective.

{\raggedright
\bibliographystyle{unsrtnat}
\bibliography{references}
}
\clearpage
\appendix
\section{Stronghold Protocol: Alliance}\label{app:stronghold-protocol}

\subsection{Why Stronghold Protocol?}

We describe the properties of Stronghold Protocol that motivate ArkBench.

\paragraph{Coupled mechanisms and persistent decisions.} Recruitment, Dispatch Center upgrades, Alliance effects, equipment, and placement jointly determine what a formation can do. Spending Funds on an upgrade can constrain the current defense while changing the Operators available in later rounds. Recruited Operators, equipment, and Alliance stacks carry consequences forward, altering both the value and feasibility of future choices.

\paragraph{Spatial reasoning and adaptation.} Terrain, enemy routes, placement, facing, and attack coverage determine which units can concentrate damage, hold a route, or support one another. Random shop offers and rewards, together with wave information revealed during the match, require the agent to revise its plans as new information becomes available.

\paragraph{Automated combat and reproducibility.} Preparation and discrete drafts concentrate the agent's decisions before the simulator resolves combat, reducing the influence of real-time input speed. Fixed simulator builds and scenario seeds support matched starting conditions. Action and settlement records make complete episodes available for replay and controlled analysis.

\subsection{Game Overview}

\begin{figure}[!t]
  \centering
  \includegraphics[width=0.94\linewidth]{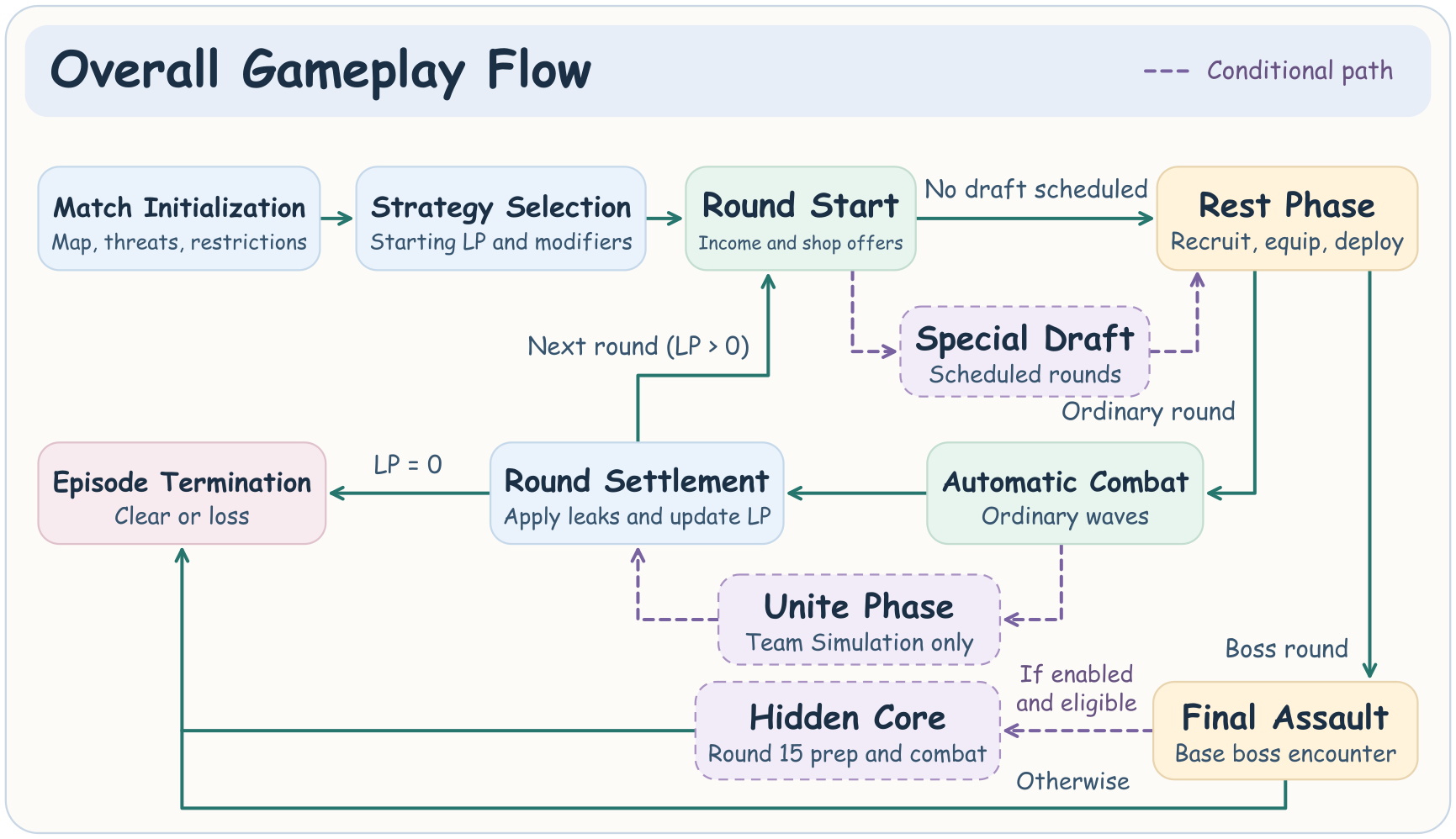}
  \caption{Gameplay flow in Stronghold Protocol: Alliance V2.2. ArkBench disables the optional Hidden Core round.}
  \label{fig:stronghold-gameplay-flow}
\end{figure}

Stronghold Protocol: Alliance is an \emph{Arknights} mode that combines auto-battler mechanics with tower defense \citep{arknights2026alliance,strongholdprotocol}. Players build defensive formations, allocate limited resources, and defend an objective against successive enemy waves. The native game supports Solo Simulation and cooperative Team Simulation. ArkBench uses Solo Simulation, where strategic choices in the evaluated episode are attributable to a single agent. Figure~\ref{fig:stronghold-gameplay-flow} summarizes the phase order.

\subsection{Match Initialization and Strategy Selection}

At initialization, players are briefed on the battlefield, enemy types, unavailable Alliances and Operators, and the final enemy leader. Each player then selects a Strategy that sets starting Life Points and grants a persistent rule modifier. Some rounds include a Special Draft (the Improv Phase), which offers a choice of benefits before the Rest Phase.

\subsection{Resource Management and Recruitment}

During the Rest Phase, players spend Funds to recruit Operators, refresh shop offers, and upgrade the Dispatch Center. Freezing the shop preserves unpurchased offers for the next round. Dispatch Center upgrades change access to higher recruitment tiers. Unspent Funds generally expire when the Rest Phase ends, with exceptions for specific Strategies.

\subsection{Operator Development and Alliance System}

Operators differ in combat role, attributes, skills, recruitment tier, and Alliance affiliations. Acquiring three copies of the same Operator produces an Elite Operator and grants an additional free recruitment choice, typically one tier higher and subject to the top-tier cap.

Core Alliances and Add-on Alliances grant effects when their respective activation conditions are met. Alliance stacks accumulate through effect-specific conditions and can strengthen an Alliance across rounds. The number of active Alliances and the number of stacks capture distinct mechanics. Formation effectiveness also depends on enemy composition, unit roles, and deployed coverage.

\subsection{Equipment and Originium Arts}

Equipment can provide lasting attributes or special effects to its assigned Operator. Originium Arts are consumable effects that can be applied to eligible targets or positions. Both mechanics add allocation decisions whose value depends on the roster, formation, and threats.

\subsection{Spatial Deployment}

Players choose tiles and facing directions for Operators on a grid. Terrain and deployment rules constrain legal positions. Attack ranges, blocking positions, enemy routes, and the coverage of support abilities determine how individual units contribute to the formation.

\subsection{Automated Combat and Round Settlement}

Once preparation ends, the simulator resolves unit deployment, movement, attacks, skill triggers, blocking, and other combat interactions. Settlement deducts Life Points for enemies that reach the objective and applies round outcomes. An ordinary round either leads to the next round or ends the episode when the objective's Life Points are depleted. In eligible Team Simulation rounds, an optional Unite Phase allows teammates to intercept leaked enemies before settlement.

\subsection{Final Assault and Episode Termination}

On the last base round, preparation leads to Final Assault, an automated encounter against an enemy leader with its own termination rules. Defeating that leader clears the base objective. During native play at eligible higher difficulties, a qualifying victory can unlock the optional Hidden Core encounter in round 15. This starts a further round with its own preparation and combat. When enabled, its outcome is recorded separately from the base clear.

ArkBench uses a difficulty scale from 1 to 20. In our evaluations, the Final Assault takes place in round 14, and the optional Hidden Core round is disabled. Table~\ref{tab:stronghold-round-structure} compares this setup with native V2.2 Solo Simulation.

\begin{table}[tbp]
  \centering
  \small
  \caption{Round structure of native V2.2 Solo Simulation and the ArkBench evaluation setup.}
  \label{tab:stronghold-round-structure}
  \begin{tabular}{@{}lrrl@{}}
    \toprule
    Ruleset & Ordinary rounds & Final Assault & Hidden Core \\
    \midrule
    V2.2 Standard Simulation & 8 & Round 9 & Unavailable \\
    V2.2 higher native difficulties & 13 & Round 14 & Round 15 if eligible \\
    ArkBench (difficulty 1--20) & 13 & Round 14 & Disabled by default \\
    \bottomrule
  \end{tabular}
\end{table}

\subsection{Alliance mechanics in the Regulation simulator}
\label{app:alliance-mechanics}

ArkBench uses the simulator's Regulation Season I ruleset (\texttt{act3autochess@V3\_1}). This catalog covers the 26 alliances in that ruleset. The bonuses below are engine mechanics.

Unless noted otherwise, an alliance counts distinct operator identities on the battlefield; a normal and an elite copy of the same operator count as one. Foresight, Marvel, and Investor also count distinct operators in the reserve, but not in the temporary overflow slots. Equipment can grant extra memberships through a Morphing Isomorph pairing. A member-count threshold turns a mechanic on, whereas $L$ denotes the accumulated layers of that specific alliance. Layers persist between rounds. Conditions that refer to a number of layers apply in addition to activation. Damage coefficients below are pre-mitigation unless specified as true damage. Eligible hits exclude several engine-tagged secondary effects, such as additional damage, periodic damage, and elemental injury, where the relevant mechanic checks for them. SP denotes skill points.

\subsubsection{Core alliances}

\begin{description}
\item[Yan (3/6).] Yan members gain $(23+0.9L)\%$ ATK. At six members, eligible hits add random elemental injury equal to 6\% of the attacker's ATK, and all enemies recover from the elemental-burst lock faster by $\min(40+0.3L,1000)\%$. The simulator samples Neural, Erosion, Burn, Apoptosis, Necrosis, and Neural as its six outcomes.

\item[Sargon (3/6).] On a member's skill activation, all fielded Sargon members gain 12 attack speed for $5+0.22L$ seconds, up to 25 concurrent stacks. At six, the simulator approximates quicksand by the union of active members' attack ranges. Covered enemies are slowed by $\min(20+0.025L,60)\%$ and take $\min(5000+25L,100000)$ Arts damage and a one-second bind every five seconds. While any fielded member has an active skill, the slow doubles (still capped at 60\%) and coverage also deals $\min(800+4L,100000)$ Arts damage per second.

\item[Victoria (3/6).] Equipped members deal $(1.25+0.008L)\times$ damage. Every 25 layers yields one Victorian Hammer with a random special effect. At six members, each ordinary item confers +40\% ATK and each advanced item +80\% ATK on its Victoria wearer.

\item[Kjerag (3/6).] Members deal $1.25\times$ damage, or $(1.35+0.01L)\times$ against Chilled or Frozen enemies. Every 100 layers yields one Kjerag Unmelting Ice. At six, battle start attempts to summon an allied Snow Mountain Giant at an open tile near a member. Its base 920 ATK and 21{,}000 HP are multiplied by $1.50+0.01\lfloor L/3\rfloor$ and $1+0.02\lfloor L/3\rfloor$, respectively; it blocks three.

\item[\AE gir (3/6).] Members gain $(35+L)\%$ max HP. At battle start, members mark the operator one tile directly ahead and can chain through marked members, processing members from left to right, then from top to bottom. Each mark inflicts 5000 physical HP loss before DEF mitigation, bypassing damage multipliers, barriers, and evasion. The eater inherits the victim's base ATK as a final additive bonus and its block count. Each victim adds layers once, equal to its operator tier, when the battle allows layer gains. At six, up to three distinct members can redeploy immediately on their first eligible knockout in the battle; opening-devour knockouts are resolved as a group.

\item[Siracusa (3/6).] On deployment, members gain $25+0.8L$ attack speed for $32+0.4L$ seconds. At six, eligible hits have a 30\% chance to apply one of stun, fear, attraction, chill, paralysis, or bind for $\min(1+0.0018L,100)$ seconds. Each enemy with at least two qualifying ailments deals $800+10L$ true damage per second to itself and enemies within 1.1 tiles.

\item[Kazimierz (3/6).] Operator deployments increase members' ATK by 20 percentage points per counted deployment for the remainder of the fight, up to $(50+L)\%$. At six, an eligible downed ground member is replaced by the rightmost valid reserve member, without recalculating alliance activation. Eligible member hits during a skill or within 30 seconds after deployment add 65\% of the member's ATK as true damage.

\item[Ursus (3/6).] Members gain $(35+0.75L)\%$ ATK and $(10+0.3L)\%$ max HP; an enemy knockout credited to a member or its summon adds two temporary layers. At six, that gain rises to four and each blocked enemy takes $(50+0.25L)\%$ of the blocker's ATK as Arts damage per second. At both active tiers the simulator defers up to $\min(15+0.05L,100)\%$ of incoming non-true damage as periodic true damage in ten one-second ticks. A new deferred hit replaces the previous timer, and the ticks stop if the source goes down.

\item[Iberia (3/6).] Eligible hits by members or their summoned units stack a 10-second Arts damage-over-time effect, up to 10 stacks at $(11+0.06L)\%$ ATK per stack per second. Six members double this periodic damage. In the simulator, the hit handler at either active tier also reduces movement speed by four percentage points per application (up to 80\%; 10-second duration) and has a 20\% chance to deal 300\% ATK as Arts damage to other enemies within 1.7 tiles. A given source can apply the effect to a particular target at most once per 0.2 seconds.

\item[Leithanien (3/6).] Members and the alliance's summons gain $(30+L)\%$ ATK. Enemy knockouts create a musical Measure at the death tile, with at most 10 living summons. At six, the cap rises to 20 and allied operator knockouts also trigger summons. Each summon is instead a Chorus with probability $\min(30+0.1L,100)\%$. Both summon types lose 10\% of max HP each second. The engine adds 20 attack speed to the Chorus itself rather than implementing the tooltip's team-wide attack-speed aura.
\end{description}

\subsubsection{Secondary alliances}

\begin{description}
\item[Precision (2/3).] Members gain $(10+1.2L)\%$ ATK. At three, the effect also covers all ranged operators; recipients ignore 30\% of enemy DEF and Arts resistance.

\item[Swift (2).] On a living member's skill end, it has probability $\min(20+0.35L,100)\%$ to recover 12 SP. At 40 layers, every living allied operator also rolls at the same probability to recover 15 SP at skill end; for Swift members the two rolls are independent.

\item[Agile (2).] Members and operators in their four orthogonally adjacent tiles gain $10+L$ attack speed; at 40 layers the aura includes all eight neighboring tiles. Overlaps do not stack, and a knocked-out member waiting to redeploy can still cover neighbors around its rest tile.

\item[Durable (2/3).] All operators gain $(25+1.2L)\%$ max HP. At three, 40\% of a nonmember's incoming damage is split among fielded Durable members. When a Durable member takes damage, the attacker can take $850+10L$ Arts damage (0.2-second trigger interval) and become 40\% more vulnerable to damage for five seconds.

\item[Aid (2/3).] All operators gain $(15+1.2L)\%$ DEF and have 30\% shorter redeployment time. At prep end, all currently active alliances gain two layers; at the upper tier they gain four. The upper member count distinguishes normal and elite versions of the same operator; the base threshold still requires two distinct identities.

\item[Foresight (2, reserve counts).] Every 10 layers yields two funds. When the alliance is active and first reaches 80 and 150 layers, Foresight operators receive an additional permanent one-fund shop discount at each milestone.

\item[Marvel (2, reserve counts).] A shop refresh has probability $\min(18+0.25L,100)\%$ of making the next refresh free. At 100 layers, manual rerolls attempt to fill the first available operator slot with an operator whose tier equals the shop level.

\item[Investor (3, reserve counts).] An operator's on-acquisition trait is triggered twice; at 100 layers it is triggered three times instead.

\item[Raid (2).] When a member's skill is ready or it has not attacked for 10 seconds, it can redeploy toward a ground enemy if its current range is empty and a legal landing tile can cover the target. It keeps its SP, and the raid grants $(25+L)\%$ ATK and max HP. At 50 layers, all operators gain 50 attack speed.

\item[Resilient (2/3).] A knocked-out ground operator has probability $\min(18+0.4L,100)\%$ of immediately redeploying. At three, eligible ground knockouts also grant five SP to all fielded allied operators.

\item[Harmony (1).] Adds one to each core alliance's counted membership if that alliance has at least one actual fielded member; does not create membership for absent core alliances. Harmony members also receive eligible effects of active core alliances.

\item[Assist Operator (2).] All operators take 20\% less physical and Arts damage. Normal and elite Assist Operators deal $1.20\times$ and $1.40\times$ damage, respectively.

\item[Solo (exactly one distinct member).] Solo members gain +60\% ATK, +60\% max HP, and 15 initial SP on deployment. The effect is inactive when two or more distinct Solo identities are fielded.

\item[Elite (2/5 elite pieces).] Counts elite pieces of any affiliation on the battlefield, including duplicate identities. At two, elite operators gain +30\% ATK. At five, their skill SP requirement is reduced by 30\%.

\item[Aggregation (2/3).] Each active member heals allied operators in its attack range each second for $(16+0.12L)\%$ of its ATK and removes elemental injury equal to $(8+0.06L)\%$ of its ATK. At three, covered operators gain $(15+0.08L)\%$ damage protection. Healing from overlapping members stacks; damage protection takes the strongest applicable value.

\item[Arcane (2/3).] On an eligible hit, a member adds Arts damage equal to $(20+0.4L)\%$ of its ATK. At three, qualifying allied damage events strip one Arts resistance point from the enemy per event, up to $\min(30+0.05L,100)$ points. The simulator also strips newly applied stealth from enemies inside a fielded Arcane member's range.
\end{description}

\subsubsection{Selectable core variants}

The following starting band choices replace the upper-tier mechanic of a core alliance. The lower-tier effect is retained unless specified below. These are additional configurations of the same alliance identity.

\begin{description}
\item[Yan (\texttt{band\_yan2}).] At six, replaces the elemental-hit and recovery clauses with one Yan's Protection summon when a legal placement exists. Each summon's HP and ATK are 30\% of the respective totals of fielded Yan operators. Its Arts attacks target up to three enemies, apply 20\% ATK as Burn injury and a 20\% elemental vulnerability near the hit, and it periodically uses a flame skill. At nine, the mechanic attempts a second summon; each summon deals damage with $1.5\times$ ATK and takes 90\% less damage.

\item[Sargon (\texttt{band\_sargon}).] At six, replaces the quicksand approximation with +12\% ATK per active skill-triggered attack-speed stack for affected Sargon members, up to +300\%.

\item[Victoria (\texttt{band\_victoria}).] At six, replaces the per-item ATK boost with sharing a member's equipment effects with neighboring operators in the eight surrounding tiles on skill activation, for $\min(30+0.1L,200)$ seconds.

\item[Kjerag (\texttt{band\_kjerag2}).] At six, replaces the giant with a battlefield-wide cold wind every 25 seconds, Chilling enemies for $20+0.1L$ seconds.

\item[\AE gir (\texttt{band\_egir}).] At six, replaces free self-redeployment with up to three substitutions by the rightmost eligible reserve members that can occupy the knocked-out members' tiles. Alliance activation is unchanged.

\item[Siracusa (\texttt{band\_siracusa}).] At six, deployment also grants stealth for $32+0.4L$ seconds. While stealthed and for 10 seconds after, eligible attacks have a 3\% chance to deal $5000+50L$ true damage and fear the target for three seconds, replacing the standard ailment and area-damage clauses.

\item[Kazimierz (\texttt{band\_kazimier}).] At six, replaces reserve substitution and true damage during skill or deployment windows. While blocking, members deal 120\% ATK as true damage to enemies within 0.8 tiles every two seconds and stun them for 0.1 seconds. When not blocking, their hits add 30\% ATK as true damage.
\end{description}

\FloatBarrier
\section{Evaluation Protocol and Reproducibility}\label{app:reproducibility}

\paragraph{Episode identity and terminal outcomes.} An evaluation instance is identified by its model configuration, difficulty, and scenario seed. The scenario seed controls the simulator's initial random conditions. A simulator-recorded victory or loss determines the episode outcome. If an interrupted attempt resumes, its continuation belongs to the same instance. An attempt without a verified terminal outcome is not classified as a gameplay loss. 

\paragraph{From action trace to metrics.} At a decision point, the harness supplies a structured state and receives a single action or an ordered preparation plan. The simulator applies actions in order and returns execution feedback. The trace records the state used for the decision and the ensuing battle settlement. For example, if a battle starts with six units, two of those units are knocked out, and one enemy breaks through, that settlement contributes $D_b=2$, $N_b=6$, and $L_b=1$. A unit knocked out more than once still counts once in that battle. The advantage score comes from the active-alliance set at the start of the last battle played, whether or not the agent wins that battle.

\paragraph{Evaluation cohort.} The difficulty-12 comparison uses 112 valid episodes (17 per GPT configuration and five each for DeepSeek Flash and GLM-5.3 Flash). Spatial metrics include every battle played in those episodes, for 1,507 battles in total, including final battles. We also report final-objective completion separately.

\FloatBarrier
\section{Human Reference Data and Score Validation}\label{app:human-reference}

\paragraph{Human records.} The dataset contains 446 end state records from human experts, representing 325 hours of gameplay. It covers Ultimate Simulation and difficulty levels 15--20. Records include the displayed last-battle round, episode status, active alliance names, and stack counts. Won and unfinished runs can both supply a record.

\paragraph{Scoring and visualization versions.} The reported model scores use the reference weights frozen on the original 403 records. Figure~\ref{fig:alliance-pairings} uses the full 446-record dataset, applying the same weighting rule to its co-activation counts.

\paragraph{Held-out check.} We tested whether pair weights learned from the original reference sample identify human combinations in records held out by players. In each of five folds, the weights were fit without the held-out groups. We compared the held-out scores against 999 randomized datasets that preserve the number of active eligible alliances per record and each alliance's frequency within each held-out round. The mean observed score was 0.245, versus 0.092 for the randomized reference. A stricter split, holding out 66 records after linking potential duplicates by time, duration, and last round, yielded 0.211 versus 0.092. These comparisons show that the score captures recurring choices beyond individual alliance popularity and the number of active alliances. 

\end{document}